# Distribution-Based Synthetic Responses Support Psychometric Item Pretesting

Joe Watson[1,2,†], Cosima Fröhner[3,†], Patrick Müller[4], Christoph Kern[5], David Stillwell[2], Luning Sun[2,†]

[1] Centre for Interdisciplinary Education (INTED), Department of Physics, University of Oslo, Oslo, Norway

[2] The Psychometrics Centre, Judge Business School, University of Cambridge, Cambridge, United Kingdom

[3] Department of Statistics, Ludwig-Maximilians-Universität München, Munich, Germany

[4] Stuttgart Business School, Stuttgart Technical University of Applied Sciences, Stuttgart, Germany

[5] Social Data Science and Statistical Learning, Ludwig-Maximilians-Universität München, Munich, Germany

† Corresponding authors: Joe Watson, Cosima Fröhner and Luning Sun.

**Correspondence to:** Joe Watson (joe.watson@fys.uio.no); Cosima Fröhner (c.froehner@campus.lmu.de); Luning Sun (ls523@cam.ac.uk).

# Abstract

Item pretesting poses a key bottleneck in psychometric test development, with the estimation of item parameters often demanding large, expensive human samples. The advent of generative artificial intelligence (AI) has intensified this constraint by enabling automated item generation at scale, increasing the number of candidate items without reducing the cost of evaluating them. We investigate whether large language models (LLMs) can address this imbalance by generating synthetic response data for preliminary item pretesting. We propose a new prompting approach, which obtains distributions of plausible responses to closed-format (Likert-type) items for hypothetical respondents and samples from these distributions to produce data suitable for item response theory calibration and automated test assembly. In Study 1, we systematically evaluated different LLM and prompting choices for generating synthetic response data to an Extraversion scale. Monte Carlo simulations revealed substantial differences across prompting conditions, with conditions omitting response probabilities performing particularly poorly in parameter recovery and item selection. In Study 2, we examined how well the selected prompt, using a closed-weight model and an open-weight model, generalised across six further scales: four established personality dimensions and two newly developed workplace scales. The results showed that this approach achieved reasonably close, but imperfect, agreement with empirical calibration based on human samples in terms of recovering item parameters and identifying stronger items. However, closer reproduction of human calibration did not guarantee better item-selection decisions: our approach generally excluded nuisance items, selected fewer potentially weak workplace items, and produced short forms with validity against human-response criteria comparable to, and sometimes exceeding, those selected using human calibration. These findings suggest that synthetic responses generated from our distribution-based prompting method are a promising means of narrowing candidate item banks before subsequent human calibration, refinement and validation.

# 1. Introduction

Psychological assessments inform research and decisions in health care, education and organisations (Hunsley & Mash, 2007; Ozer & Benet-Martínez, 2006; Sackett et al., 2022). Developing such assessments is a multi-stage process, often involving pretesting potential test items (Irwing & Hughes, 2018). Recent advances in artificial intelligence have introduced new possibilities for automating parts of the test creation pipeline. In particular, large language models (LLMs) have demonstrated considerable promise in generating psychological assessment items (Götz et al., 2024; Barends & de Vries, 2025). However, such advances have inadvertently intensified a key bottleneck – pretesting items from large candidate item pools.

Researchers have begun investigating whether LLMs can also support item evaluation as well as generation. Some have tried to exploit the semantic information contained in questionnaire items. Hernandez and Nie (2023) demonstrated how language-based representations can support personality-scale development and evaluation, while Hommel and Arslan (2025) showed that LLMs can predict empirical relationships (including item correlations) between psychological items and scales from their wording alone. However, these psychometric predictions made from item wording do not directly generate respondent-level response data suitable for conventional item response theory (IRT) calibration. This points to an alternate angle – generating synthetic questionnaire responses suitable for common psychometric analyses.

This alternative has attracted growing research on LLM-generated questionnaire responses. Previous studies have commonly prompted LLMs to provide individual questionnaire responses on behalf of hypothetical respondents (i.e., personas) described by demographic characteristics, personality traits or other contextual information (de Winter et al., 2024; Bisbee et al., 2024). The resulting synthetic responses can exhibit structured personality-like patterns, although they do not necessarily reproduce human response distributions or relationships between items (de Winter et al., 2024; Serapio-García et al., 2025; Cipriani et al., 2025). One concern with eliciting individual responses is that synthetic data may exhibit restricted variability, particularly when hypothetical respondents are described using only limited information (Bisbee et al., 2024). Stojanov (2026) found that adding Big Five information to artificial personas improved aspects of their correspondence with human respondents, but individual-level agreement remained modest. Similarly, Lutz et al. (2025) systematically compared persona-prompting strategies, finding that prompt formulation affected the alignment of simulated responses with human data. Other work has explored generating response distributions rather than individual answers. Cao et al. (2025), for example, fine-tuned LLMs against observed human distributions to simulate country-level survey responses. They found that this approach improved distributional agreement yet still encountered difficulties with unseen questions. Together, these studies demonstrate that both the information supplied to LLMs and the way responses are generated affect the synthetic data produced, but leave open which approaches best support downstream psychometric analyses.

A smaller body of research has examined synthetic responses directly in item calibration and selection. Liu et al. (2025) found that some LLM-generated responses could recover aspects of human-derived IRT parameters for educational assessments. Acquaye et al. (2026) similarly demonstrated that these could support the estimation of item difficulty, while Chen et al. (2026) found some, albeit limited, agreement in discrimination estimates for reading comprehension items. Moving beyond parameter estimation, Markey et al. (2025) used artificial personas to generate personality questionnaire responses and selected items, which subsequently demonstrated encouraging reliability and validity when administered to human respondents. Together, these studies establish the potential of synthetic responses for item evaluation and selection. However, the effects of LLM choice and individual prompting components on IRT calibration and subsequent item selection remain insufficiently understood.

A separate question is how the usefulness of synthetic responses should be evaluated. Research on synthetic data distinguishes between statistical fidelity, concerning resemblance to real data, and task-specific utility, concerning performance in downstream applications (Snoke et al., 2018; Hansen et al., 2023). For psychometric item pretesting, reproducing human-derived item parameters and selections (fidelity) is informative, but does not necessarily identify the items that produce the most useful short form (utility).

One practical potential of synthetic responses lies in identifying promising items before collecting human calibration data. Rather than administering large candidate item pools to substantial human samples, researchers could use synthetic responses to select a smaller set for subsequent human calibration and validation, potentially reducing the cost and burden of test development. This might be particularly important where calibration samples are difficult to recruit, such as for people with rare clinical conditions or specialised professional groups (Bonevski et al., 2014; Slade et al., 2018). Realising this potential requires identifying which models and prompting strategies support effective item selection, and establishing whether these approaches generalise beyond the scales on which they were developed.

Previous research has evaluated synthetic-selected scales on their reliability and validity in human samples (e.g., Markey et al., 2025). A possibly more robust approach is to compare synthetic- and human-calibrated item selections directly, assessing both their agreement (fidelity) and their performance against common human-response criteria (utility). In this paper, we evaluate parameter agreement, overlap in the selected items, problematic-item avoidance and the validity of short forms.

This paper addresses three research questions:

1. How do LLM choice and prompting strategy affect the psychometric performance of synthetic responses?
2. How closely do synthetic responses reproduce human-derived IRT parameters and item-selection decisions?
3. Can synthetic responses support preliminary item-selection decisions that perform as well as those based on human calibration?

We investigate these questions across two studies. Study 1 examines the effects of LLM choice and prompt specification using an Extraversion scale. We compare four LLMs, evaluate the distribution-based prompting approach against a simpler demographics-only direct-response condition, and systematically remove individual prompt components to assess their contribution to psychometric performance. This allows us to identify a promising prompting specification and select one closed and one open-weight model for further investigation.

Study 2 examines whether the selected approach generalises to personality measures beyond the Extraversion scale used for its development. Using the same prompting specification for both models, we evaluate their performance across six additional personality scales: four based on the remaining Big Five personality dimensions (i.e., all excluding Extraversion) and two newly developed workplace scales. The latter also provide an opportunity to evaluate synthetic item selection based on item banks that are newly developed by LLMs. These items are perhaps less well developed than those used to measure established traits. Importantly, the workplace item banks had not been publicly released before the synthetic responses were generated, making their inclusion in the evaluated models’ training data unlikely.

# 2. Methods

## 2.1. Overview of the methodological approach

Our approach uses LLMs to generate synthetic questionnaire responses for hypothetical respondents, which are then subjected to conventional psychometric analyses. We investigated how model choice and prompting strategy affected the fidelity and utility of these responses for item pretesting. Synthetic and human response data were separately used to estimate IRT parameters and select 10-item short forms through automated test assembly (ATA). The human-data conditions served different purposes. For the five Big Five-based scales, the full human training samples provided references for IRT parameters and item-selection decisions, while smaller samples of 100, 300 and 1,000 respondents (Human 100, Human 300 and Human 1,000) provided calibration benchmarks at different sample sizes. For the two workplace scales, the 224-person calibration sample served as the human reference, with Human 100 providing the smaller-sample benchmark. Synthetic responses provided an alternative source of calibration data, while random item selection served as a benchmark requiring no calibration. All selected short forms were subsequently evaluated using independent human responses to assess their downstream performance.

We evaluated our trialled methods at three levels: agreement between synthetic- and human-reference derived IRT parameters; the composition of selected short forms, including item overlap and avoidance of (potentially) problematic items; and short-form performance, including validity, internal consistency and facet coverage. Short-form validity was assessed using raw sum scores from actual human respondents, rather than scores derived from the fitted IRT models. As a benchmark, the synthetic approach was compared with item pretesting based on empirical human samples of different sizes. Figure 1 illustrates the response-generation, item-selection and evaluation framework.

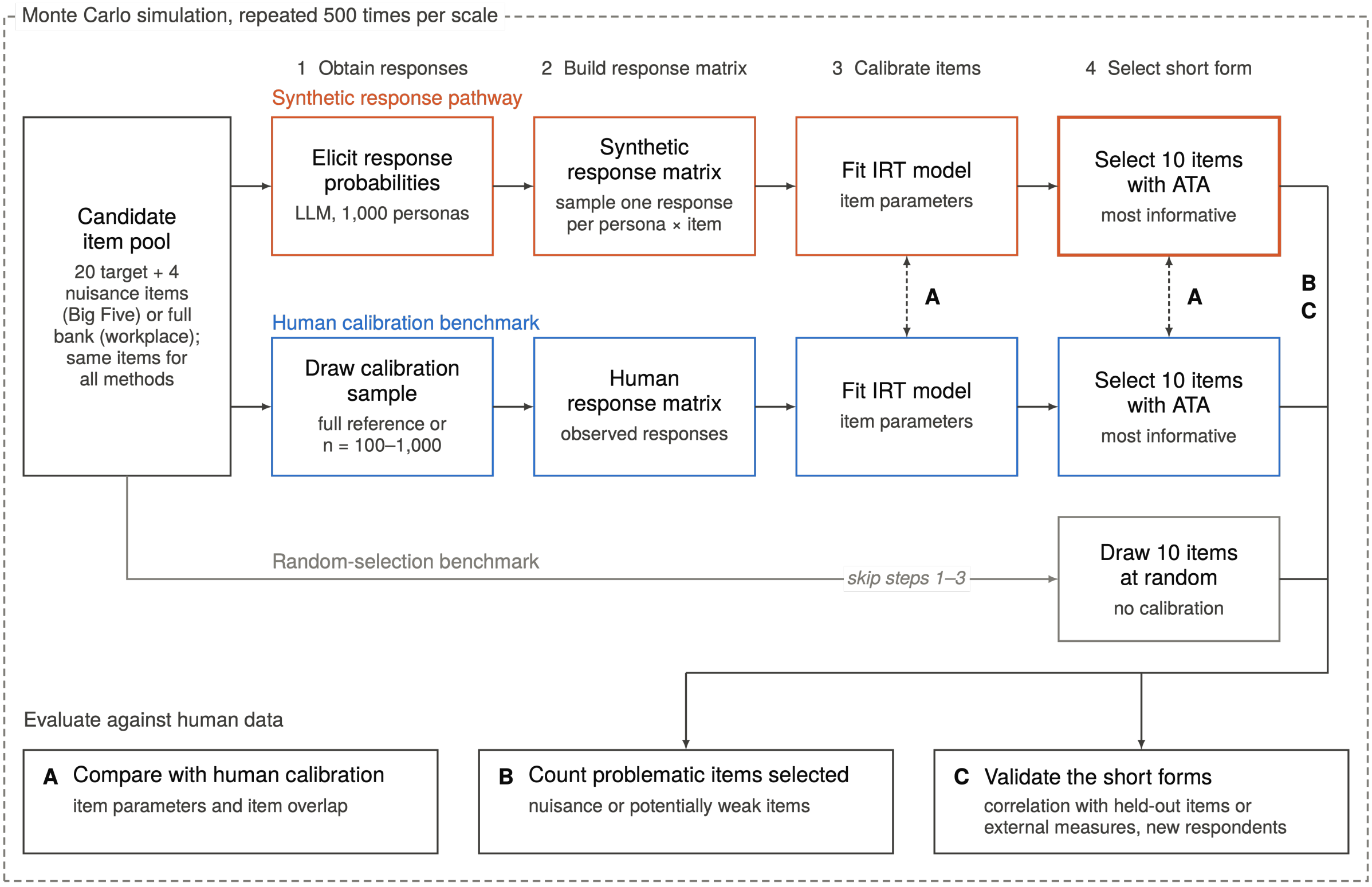

**Figure 1**

*Overview of the synthetic-response item-pretesting and evaluation framework.*

*Note.* The synthetic pathway illustrates probability-based response generation; the two single-response conditions are not shown. Validity was assessed using independent human responses to 40 held-out same-trait items (Big Five scales) or external convergent measures (workplace scales). Additional analyses examined internal consistency and facet coverage. LLM outputs were obtained once and reused across repetitions.

We used repeated Monte Carlo simulations to assess the performance of item-selection methods across different sampling conditions, rather than relying on a single set of candidate items and respondents. For the established personality scales, repetitions varied candidate-item composition, human calibration samples and sampled synthetic responses. For the newly developed workplace scales, candidate items remained fixed, while human calibration and evaluation samples and synthetic responses varied across repetitions. Within each repetition, methods were evaluated using the same candidate items and human evaluation sample. This allowed us to assess average performance and variability across different item-selection scenarios, reducing dependence on any particular selection of items or respondents.

## 2.2. Human response datasets

Human responses to five Big Five-based personality scales were obtained from a publicly available dataset of online administrations of the IPIP-NEO-300 (Johnson, 2014). Each scale comprised 60 items corresponding to one of the following traits: Extraversion, Openness, Neuroticism, Agreeableness or Conscientiousness. The scales were analysed independently, using unidimensional IRT models to represent each broad personality trait. Notably, four items randomly drawn from the other scales were added into each scale, serving as nuisance items that should be identified during item pretesting. Items were rated on a five-point scale from Inaccurate to Accurate. The original data was split into two sets according to chronological order comprising 153,570 training (less recent half) and 153,571 independent evaluation respondents (more recent half). For each scale, respondents with missing responses to any of the 60 target items or four additional nuisance items were excluded, resulting in scale-specific complete-case samples (Table 1). The filtered training datasets provided the full-human calibration references, as well as a pool for the Monte Carlo simulations that randomly drew smaller calibration samples of 100, 300 and 1,000 respondents which represent potential sample sizes that could feasibly be used in empirical pretesting. The separate evaluation datasets were used to assess the resulting short forms.

Human data for Work Conscientiousness and Work Honesty-Humility were collected through Prolific in March 2023. Participants were required to be native English speakers, to have completed at least 50 previous Prolific surveys, and to be currently employed or employed within the preceding 12 months. The dataset comprised 324 respondents who completed both workplace scales alongside external convergent measures: IPIP Conscientiousness (Maples-Keller et al., 2019) and HEXACO Honesty–Humility (Ashton & Lee, 2009) respectively. Of the 323 respondents who reported their nationality, 238 (73.7%) reported UK nationality. Respondents reported 14 nationalities in total. The workplace item banks were originally generated using GPT-3.5 with the prompt shown in Appendix A and comprised 19 Work Conscientiousness items and 20 Work Honesty-Humility items in the analyses (Section 2.5). Unlike the established personality scales, the workplace calibration and evaluation samples varied across Monte Carlo repetitions. In each repetition, the 324 respondents were randomly partitioned into 224 calibration respondents and 100 independent evaluation respondents. A smaller calibration sample of 100 was drawn from the 224-person group.

**Table 1**

*Human sample sizes and calibration benchmarks across the seven scales*

| Scale | Human data available | Human-reference calibration $n$ | Other human calibration sample sizes | Human evaluation $n$ |
| --- | --- | --- | --- | --- |
| *Panel A. Big Five-based personality scales* | | | | |
| Extraversion | 153,570 train; 153,571 evaluate | 122,969 | 100, 300, 1,000 | 121,886 |
| Openness | 153,570 train; 153,571 evaluate | 123,026 | 100, 300, 1,000 | 122,425 |
| Neuroticism | 153,570 train; 153,571 evaluate | 124,747 | 100, 300, 1,000 | 124,026 |
| Agreeableness | 153,570 train; 153,571 evaluate | 124,254 | 100, 300, 1,000 | 124,333 |
| Conscientiousness | 153,570 train; 153,571 evaluate | 121,998 | 100, 300, 1,000 | 121,562 |
| *Panel B. Newly developed workplace scales* | | | | |
| Work Conscientiousness | 324 total | 224 | 100 | 100 |
| Work Honesty-Humility | 324 total | 224 | 100 | 100 |

*Note.* $n$ = number of respondents. For the Big Five-based scales, reference calibration and evaluation sample sizes reflect complete-case filtering, with responses coded as zero treated as missing; these respondent pools remained fixed across repetitions. For the workplace scales, sample sizes refer to each Monte Carlo repetition, with the 100-person calibration sample drawn from the 224-person calibration group.

## 2.3. Synthetic response generation

### Synthetic respondent profiles

For each scale, we generated 1,000 hypothetical respondent profiles, varying in trait standing and demographic characteristics. Latent trait values were sampled from a standard normal distribution truncated at −3 and +3, then converted into percentiles. The LLM received these percentiles only, not the underlying normally distributed values. Each percentile was assigned a descriptive label, ranging from extremely low to extremely high. Demographic characteristics, including age, gender and country, were sampled independently from predefined probability distributions, described below.

Separate profiles were generated for each scale, using varying demographic probabilities. For Extraversion, sampling probabilities were estimated from the first half of responses (training portion) of the original IPIP dataset. For the four other Big Five-based scales, we used a simplified and Western-focused specification: equal probabilities for male and female gender, uniformly sampled ages from 18 to 80 years, and equal probabilities for the UK and USA. For the two workplace scales, demographic probabilities were estimated from the full human sample of 324 respondents. The realised demographic characteristics of the 1,000 profiles per scale are reported in Appendix B (Table B1). Profiles remained fixed across items and prompting conditions within each scale, creating the same hypothetical respondents for comparisons.

## Prompt components and ablation design

We developed a prompting strategy comprising five components: (1) trait information, including the hypothetical respondent's trait standing and a construct description developed with assistance from ChatGPT (GPT-5.6 Sol, accessed via web browser), specifying characteristics associated with higher and lower trait levels; (2) variation detail encouraging plausible differences among respondents sharing a profile; (3) demographic information, including age, gender and country; (4) association information clarifying that items could indicate higher, lower or neither standing on the target trait; and (5) instructions to provide probabilities across response categories rather than a single answer (Appendix C, Figure C1). These components formed the basis of the Study 1 prompt-ablation experiment.

Five alternative conditions were created by removing individual prompt components while retaining the remaining instructions wherever possible. In the no-probabilities condition, the model was asked to provide a single response rather than a probability distribution. This required adapting the prompt from describing a population of respondents to describing an individual respondent, including removing the population-level variation instructions. The other conditions retained the probabilistic response format. These six prompting conditions are summarised in Table 2. The complete, unablated prompt, annotated to identify its components, is provided in Appendix C (Figure C1).

**Table 2**

*Prompt components retained in each ablation condition*

| Prompt condition | Trait information | Variation detail | Demographics | Association information | Response probabilities |
| --- | --- | --- | --- | --- | --- |
| Full prompt | ✓ | ✓ | ✓ | ✓ | ✓ |
| No trait information | × | ✓ | ✓ | ✓ | ✓ |
| No variation detail | ✓ | × | ✓ | ✓ | ✓ |
| No demographics | ✓ | ✓ | × | ✓ | ✓ |
| No association information | ✓ | ✓ | ✓ | × | ✓ |
| No probabilities | ✓ | × | ✓ | ✓ | × |

*Note.* ✓ indicates that the component was retained; a red × indicates that it was removed. In the no-probabilities condition, the variation statement was also removed because the prompt elicited a single individual response rather than a response distribution across similar respondents. See Appendix C (Figure C1) for the annotated full prompt. The demographics-only direct-response comparison condition does not feature in this ablation-focused table.

Alongside these six prompting conditions, we included a demographics-only direct-response comparison condition. This prompt provided the questionnaire item and response options together with the hypothetical respondent's gender, age and country, but omitted trait information and additional instructions concerning response variation or trait–item associations. The LLM was asked to provide a single response rather than response probabilities. An example is provided in Appendix C (Figure C2).

## Large language models

Study 1 used four LLMs: OpenAI GPT-5.6 Luna, Anthropic Claude Haiku 5.5, Xiaomi MiMo-V2.6-Flash and DeepSeek Flash V4.1. The former two were closed models, whereas the latter were open-weight models. All models were accessed through the OpenRouter API. Each of the seven prompting conditions was evaluated with every model, allowing us to compare prompt specifications across models. All requests specified a temperature of zero through OpenRouter, although this setting was likely not applied to Claude Haiku 5.5 (where this temperature value is not permitted).

### Generation and sampling of synthetic responses

In each LLM query, the LLM received one persona, one questionnaire item with its five response options, alongside the information and instructions specified by the prompting condition. In the probability-based conditions, the model was asked to estimate the proportions of respondents sharing the described profile who would select each response option. The elicited probabilities were parsed and, where necessary, normalised to sum to one before being stored for subsequent analysis. These probabilities represent an LLM-estimated categorical response distribution for each hypothetical respondent–item combination, from which individual responses were then sampled.

Synthetic response datasets were constructed by sampling one response for each persona-item combination from its corresponding categorical probability distribution. During Monte Carlo simulations, responses were resampled from these saved probabilities, while the underlying personas and LLM outputs remained fixed. Thus, the models were not queried again in each repetition. In the two single-response conditions (no probabilities and demographics-only direct response), the LLM instead provided a single response for each persona-item combination. These responses formed a fixed dataset that was reused across Monte Carlo repetitions, rather than resampled. The resulting synthetic response matrices were used for IRT calibration and automated item selection, as described in the study-specific procedures below.

## 2.4. Study 1: Model and prompt investigation

Study 1 used an Extraversion item bank derived from the IPIP-NEO-300, comprising 60 target items and four deliberately introduced nuisance items drawn from other personality scales. The nuisance items provided a means of assessing whether item-selection methods could distinguish content relevant to Extraversion from off-construct items, which is one of the objectives of pretesting in practice.

We conducted 500 Monte Carlo repetitions for each LLM and prompt combination. In each repetition, 20 items were randomly selected from the 60 Extraversion items and combined with the four nuisance items, producing a 24-item candidate pool. The remaining 40 Extraversion items formed a held-out set for evaluating the selected short forms. The composition of the candidate and held-out item sets therefore varied across repetitions.

Within each repetition, the same candidate pool was calibrated using the full human training set, smaller human samples of 100, 300 and 1,000 respondents, and the synthetic response dataset. The smaller human samples were newly drawn from the training data in each repetition, while synthetic responses were resampled from the saved LLM-generated probability distributions – except in the two single-response conditions where this was not possible. This design enabled direct comparisons between calibration approaches under matched item-selection conditions.

To calibrate the items, we fitted a unidimensional graded response model (GRM) using the mirt package in R. Estimation employed the expectation-maximisation algorithm, with a maximum of 5,000 cycles. Where response categories were unobserved, categories were collapsed as necessary for model estimation. Items with insufficient response variation were excluded from the corresponding calibration, and fitting failures were recorded. No minimum discrimination-parameter threshold was imposed for item exclusion. Human item responses were already keyed in the intended scoring direction; synthetic responses were reverse-coded where needed.

Before item calibration, we assessed the dimensionality and model fit of the complete 60-item Extraversion bank (presented alongside corresponding diagnostics for the Study 2 scales in Appendix D). These analyses indicated departures from strict unidimensionality. However, the Five-Factor Model distinguishes broad personality domains from narrower facets (Costa & McCrae, 1995); and, multidimensional item responses do not preclude meaningful broad-trait scores or the practical use of unidimensional IRT models (Reise et al., 2010). Indeed, previous research has documented substantial departures from one-factor fit in established Big Five scales alongside evidence supporting reliable and valid broad-domain scores (Føllesdal & Soto, 2022). We therefore treated the unidimensional GRM as a pragmatic approximation for preliminary item selection.

Following calibration, we used the same greedy maximin automated test assembly (ATA) procedure to select a 10-item short form for each condition. Starting with an empty form, the algorithm sequentially selected the item that maximised the minimum accumulated test information across a latent-trait grid from –2 to +2, in increments of 0.1. Mean information across the grid was used to resolve ties. No further constraints were imposed on item selection. As an additional benchmark, 10 items were randomly selected from the original 24-item candidate pool without IRT calibration or ATA. The resulting item parameters and short forms were evaluated against the human-reference calibration and independent human-response criteria (described in Section 2.6).

Study 1 informed the choice of prompting specification and models for evaluation across additional scales (in Study 2: Section 2.5). Selection was based primarily on the held-out validity of the resulting short forms, alongside secondary measures of calibration and item-selection performance (parameter agreement, item overlap and nuisance-item selection). The specification omitting variation detail (dubbed “No variation detail”) performed strongly across the investigated models and was therefore retained as a common prompting approach (Section 3.1). OpenAI GPT-5.6 Luna and Xiaomi MiMo-V2.6-Flash were selected as strong-performing closed and open-weight models, respectively. Retaining both enabled us to examine whether the selected prompting approach generalised across different model families. Retaining an open-weight model also enabled us to explore the generalisability of an approach suitable for local deployment (without reliance on a proprietary model API).

## 2.5. Study 2: Generalisation across additional scales

Study 2 evaluated the selected prompting specification (No variation detail) using OpenAI GPT-5.6 Luna and Xiaomi MiMo-V2.6-Flash across six additional personality scales. The same prompting specification was retained for both models, with construct descriptions, questionnaire items and respondent profiles adapted to each scale.

**Study 2a: Established personality scales**

Study 2a examined four Big Five-based scales measuring Openness, Neuroticism, Agreeableness and Conscientiousness. Each comprised 60 target items from the IPIP-NEO-300 and four nuisance items drawn from other personality scales. The procedure followed Study 1, with 500 Monte Carlo repetitions per scale. In each repetition, 20 target items were randomly selected and combined with the four nuisance items to form a 24-item candidate pool. The remaining 40 target items provided the held-out validity criterion.

Calibration used the full human training sample, smaller human samples of 100, 300 and 1,000 respondents, and synthetic responses generated by the two selected models. As in Study 1, GRMs were fitted and the greedy maximin ATA procedure selected 10-item short forms. The same random-selection baseline was also included. The resulting forms were, once more, evaluated using held-out human responses.

**Study 2b: Newly developed workplace scales**

Study 2b examined two newly developed scales: Work Conscientiousness and Work Honesty-Humility. The original item banks contained 20 GPT-3.5-generated items per scale, although one Work Conscientiousness item was inadvertently omitted when the questionnaire was set up on Prolific, so no human responses were collected for it. The analyses therefore used 19 Work Conscientiousness items and 20 Work Honesty-Humility items. Unlike the established personality scales, these candidate banks remained fixed across Monte Carlo repetitions.

Each scale was evaluated across 500 repetitions. In each repetition, the 324 human respondents were randomly partitioned into 224 calibration respondents and 100 evaluation respondents, with a smaller calibration sample of 100 drawn from the 224-person calibration set. The 224-person sample served as the reference for comparisons with synthetic calibration using OpenAI and Xiaomi models. As with all other scales, random item selection provided an additional benchmark.

Item responses were reverse-coded where necessary. Further, although items were originally administered using a five-point agreement scale (ranging from Disagree to Agree), all responses – human and LLM – were dichotomised. This dichotomisation was carried out to address limited response-category coverage within the human sample: categories 1 to 3 (Disagree to Neutral) were coded zero, and categories 4 and 5 (Slightly Agree to Agree) were coded one. A unidimensional two-parameter logistic (2PL) model was then fitted separately for each calibration method using mirt. The same greedy maximin ATA procedure selected 10-item short forms.

Selected forms were evaluated using the 100 held-out human respondents in each repetition. Unlike the established personality scales, there were no additional held-out items from the candidate banks. Instead, convergent validity was assessed against separately administered IPIP Conscientiousness and HEXACO Honesty-Humility measures, respectively. We also examined the selection of items that our research team considered to be potentially weak: three Work Conscientiousness items and six Work Honesty-Humility items (Appendix E, Tables E1 and E2).

## 2.6. Evaluation measures

### Agreement with human calibration

We assessed the extent to which synthetic responses reproduced human-derived IRT parameters and item-selection decisions. Parameter agreement was evaluated using the absolute differences between item discrimination estimates obtained from synthetic and human-reference calibration. Within each Monte Carlo repetition, we calculated the median absolute difference across items with available estimates from both methods. These repetition-level medians were then averaged to summarise agreement. We focused on discrimination rather than threshold parameters because the latter were less directly comparable when response categories differed between calibration samples (e.g., if the human100 respondents did not endorse all response categories, but those in other approaches did).

### Item-selection agreement

Item-selection agreement was assessed through overlap with the human-reference short form, defined as the number of items shared between each method's selected 10-item form and the corresponding human-reference form within the same repetition. Yet, we considered it possible that achieving proximity to a human-created solution did not guarantee success - leading to the inclusion of other measures.

### Identification of problematic items

We examined whether the selected short forms included items considered potentially unsuitable for the intended construct. For the five Big Five-based scales, four nuisance items from other personality dimensions were deliberately included in each candidate pool. We recorded the number of these items selected for each short form - their inclusion indicated poor performance that failed to exclude off-construct content.

For the workplace scales, we instead counted the number of items flagged by the research team as potentially weak: three Work Conscientiousness items and six Work Honesty-Humility items (Appendix E, Tables E1 and E2). Unlike the deliberately introduced nuisance items, these flags reflected concerns about item quality rather than clear evidence of unsuitability.

### Validity of selected short forms

A key measure of item-selection performance was the correlation between each selected 10-item short form and a human-response validity criterion. Short forms were scored using raw sums of the item responses. We calculated both Pearson product-moment and Spearman rank correlations.

For the five Big Five-based scales, validity was assessed by correlating each short-form score with the sum of the 40 held-out same-trait items, using the independent human evaluation dataset. For the workplace scales, which had no additional held-out candidate items, we assessed convergent validity using separately administered measures: IPIP Conscientiousness (Maples-Keller et al., 2019) for Work Conscientiousness and HEXACO Honesty-Humility (Ashton & Lee, 2009) for Work Honesty-Humility. Workplace short forms were scored using dichotomised responses. Within each repetition, all methods were evaluated against the same criterion using the same human respondents.

### Internal consistency

Cronbach's alpha was calculated for each selected 10-item short form using held-out human evaluation responses. We used the conventional unstandardised form, based on the five-category responses for the Big Five-based scales and dichotomised responses for the workplace scales. All selected items were retained (including those with zero variance), provided that alpha could be calculated. Thus, internal consistency was evaluated with the same evaluation sample used across methods within each repetition.

### Facet coverage

For the five Big Five-based scales, we also examined the breadth of construct representation in the selected short forms. Using the established IPIP-NEO item classifications (provided by Johnson, 2014), we counted the number of distinct facets represented by the selected items. Each personality scale comprises six facets, giving a possible coverage score from zero to six. Nuisance items were not credited with representing any facet of the target construct. We note that facet coverage was not assessed for the newly developed workplace scales, as no established facet classifications were available.

## 2.7. Statistical analysis

Results were summarised across 500 Monte Carlo repetitions per scale. For each evaluation measure, we calculated mean performance by calibration method and differences relative to human-reference benchmarks. Comparisons were paired within repetitions, ensuring that methods were evaluated using the same candidate items and human evaluation respondents.

Inferential results reported in this manuscript focused on paired differences in short-form validity between synthetic methods and human-reference calibration. Two-sided paired t-tests were used, with 95% confidence intervals calculated using the t distribution. Holm corrections were applied separately for each scale and validity outcome within the corresponding family of synthetic-versus-human calibration comparisons. Comparisons with smaller human calibration samples and random item selection are reported descriptively. Confidence intervals were not adjusted for multiple comparisons. Pearson and Spearman correlations were analysed as separate outcomes. Internal consistency and facet coverage were summarised descriptively.

Fitting failures and item exclusions were recorded and retained in the simulation results. These were particularly relevant to the newly developed workplace scales, where limited response variation sometimes prevented fitting the IRT model to human responses. For these scales, nonconverged 2PL models were also treated as fitting failures. A failure affecting one method did not invalidate successful results from other methods in the same repetition. Descriptive statistics therefore used available results, while paired comparisons included only repetitions with valid results for both methods. Consequently, some analyses included fewer than 500 comparisons.

# 3. Results

## 3.1. Study 1: Effects of model and prompt specification

The full distribution-based prompt outperformed the simpler demographics-only direct-response condition across the evaluation measures averaged over the four LLMs (Table 3; Appendix F, Table F1). It achieved higher Pearson validity (.856 versus .776), greater overlap with the human-reference short form (7.14 versus 3.98 items), and fewer nuisance items selected (0.003 versus 1.356). These findings indicate that the choice of response-generation approach influenced the usefulness of synthetic data for item pretesting.

Our prompt component ablation enabled initial exploration of which components of the full prompt might have contributed to its superior performance. Across the four LLMs, removing the variation-detail component produced the strongest average performance among the six prompting conditions (see Table 2 and Appendix C, Figure C1, for the prompt specifications; see Table 3 and Appendix F, Table F1, for results). This specification yielded the smallest discrimination-parameter differences from human calibration, greatest item-selection overlap and highest Pearson and Spearman validity. By contrast, the no-probabilities condition performed substantially worse across all measures, including markedly greater nuisance-item selection. Removing trait information also impaired performance, whereas removing demographic or association information had comparatively little effect. These findings supported retaining the no-variation-detail specification for subsequent evaluation, although it was not the best-performing condition for every individual model.

**Table 3**

*Prompt-comparison results*

| Prompt condition | Median absolute *a*-parameter difference | Overlap with reference (/10) | Nuisance items selected | Pearson $r$ | Spearman $\rho$ |
| --- | --- | --- | --- | --- | --- |
| Full prompt | 0.346 | 7.14 | 0.003 | .856 | .846 |
| No association information | 0.314 | 7.02 | 0.007 | .854 | .843 |
| No demographics | 0.313 | 6.99 | 0.000 | .855 | .844 |
| No variation detail | 0.289 | 7.36 | 0.000 | .861 | .851 |
| No response probabilities | 9.418 | 1.66 | 3.439 | .648 | .627 |
| No trait information | 0.897 | 4.16 | 1.695 | .784 | .769 |
| Demographics-only direct response | 1.153 | 3.98 | 1.356 | .776 | .761 |

*Note.* Values are unweighted averages of the four model-specific means, calculated across available successful Monte Carlo repetitions. The parameter column reports the mean of repetition-level median absolute differences in item discrimination relative to human-reference calibration. Overlap indicates the number of selected items shared with the human-reference short form. Validity correlations compare selected short-form scores with held-out human item scores. The no-probabilities condition had fewer than the target 500 successful Monte Carlo repetitions for DeepSeek Flash V4.1 (482), OpenAI GPT-5.6 Luna (482) and Xiaomi MiMo-V2.6-Flash (478); Claude Haiku 5.5 had 500. The Demographics-only direct response condition had fewer than 500 successful repetitions for DeepSeek Flash V4.1 (499) only. Model-specific results for all seven prompting conditions are provided in Appendix F (Table F1).

With the selected prompt (i.e., No variation detail), all four LLMs showed substantial, yet imperfect, agreement with human-reference calibration on Extraversion (Table 4). The synthetic approaches selected approximately seven to eight of the ten human-reference items, with mean median absolute discrimination-parameter differences ranging from .216 to .385. All four avoided nuisance items entirely and achieved higher mean Pearson and Spearman validity than the full-human reference. These validity advantages were statistically significant in paired comparisons with the human reference (Pearson: $\Delta r$ = .0068–.0125; Spearman: $\Delta\rho$ = .0053–.0126; all Holm-adjusted $p < .001$; Appendix G, Table G1). Nevertheless, even smaller human calibration samples (including the Human 100 comparator) typically reproduced the reference parameters and item selections more closely.

**Table 4**

*Model comparison and human benchmarks on Extraversion*

| Method | Median absolute *a*-parameter difference | Overlap with reference (/10) | Nuisance items selected | Pearson $r$ | Spearman $\rho$ |
| --- | --- | --- | --- | --- | --- |
| GPT-5.6 Luna | .238 | 7.63 | 0.000 | .864 | .855 |
| Claude Haiku 5.5 | .385 | 7.50 | 0.000 | .861 | .851 |
| MiMo-V2.6-Flash | .216 | 7.56 | 0.000 | .859 | .850 |
| DeepSeek Flash V4.1 | .317 | 6.75 | 0.000 | .859 | .848 |
| Human reference | .000 | 10.00 | .032 | .852 | .842 |
| Human 100 | .208 | 8.40 | .184 | .847 | .837 |
| Human 300 | .115 | 9.08 | .108 | .850 | .840 |
| Human 1,000 | .064 | 9.47 | .054 | .851 | .842 |
| Random selection | — | 4.32 | 1.542 | .790 | .775 |

*Note.* All synthetic methods use the no-variation-detail prompt. Results are means across 500 Monte Carlo repetitions. Validity correlations compare the selected 10-item short form with held-out human item scores. Overlap indicates the number of selected items shared with the human-reference short form; the parameter difference is calculated relative to the human-reference calibration.

GPT-5.6 Luna achieved the highest validity among the four models (Pearson $r = .864$; Spearman $\rho = .855$). MiMo-V2.6-Flash showed the closest discrimination-parameter agreement with the human reference (mean median absolute difference = .216) and slightly higher validity than DeepSeek Flash V4.1, the other open-weight model, on Spearman correlation. On this basis, these two LLMs were selected as the closed- and open-weight representatives, respectively, for Study 2.

## 3.2. Study 2: Generalisation across additional scales

### Study 2a: Established personality scales

Across the four additional Big Five-based scales, human calibration samples generally reproduced the human-reference item parameters and selections more closely than the synthetic methods (Table 5). Discrimination-parameter differences were generally greater for synthetic calibration than for even the smallest human calibration sample ($n = 100$). The same held true for short-form item selection. Nevertheless, the synthetic methods showed meaningful agreement with human-reference selections, typically sharing approximately six to eight of the ten selected items.

We note that synthetic methods proved adept at excluding nuisance items. Both models avoided these items entirely across Openness, Neuroticism, and Conscientiousness with Agreeableness as an exception where GPT-5.6 Luna selected some, albeit very few, nuisance items (mean = .026), still outperforming all human approaches, including the human-reference (.038). MiMo-V2.6-Flash, however, selected considerably more (mean = .322).

**Table 5**

*Short-form performance across six additional scales*

| ***Panel A. Additional Big Five traits*** | | | | | | | |
|---|---|---|---|---|---|---|---|
| **Scale / Method** | **Median $\lvert\Delta a\rvert$** | **Overlap (/10)** | **Nuisance items** | **Pearson $r$** | **Spearman $\rho$** | **Cronbach's $\alpha$** | **Facets (/6)** |
| **Openness** | | | | | | | |
| Human reference | — | — | .080 | .722 | .714 | .717 | 4.42 |
| Human 100 | .243 | 7.21 | .254 | .714 | .706 | .675 | 4.54 |
| Human 300 | .133 | 8.24 | .090 | .720 | .712 | .705 | 4.47 |
| Human 1,000 | .077 | 8.95 | .064 | .723 | .716 | .713 | 4.48 |
| GPT-5.6 Luna | .244 | 6.54 | .000 | .757 | .750 | .717 | 4.20 |
| MiMo-V2.6-Flash | .274 | 6.16 | .000 | .754 | .747 | .704 | 4.44 |
| Random | — | 4.21 | 1.542 | .677 | .666 | .524 | 4.83 |
| **Neuroticism** | | | | | | | |
| Human reference | — | — | .000 | .865 | .856 | .853 | 4.19 |
| Human 100 | .205 | 7.84 | .070 | .864 | .855 | .837 | 4.43 |
| Human 300 | .116 | 8.66 | .002 | .866 | .858 | .849 | 4.26 |
| Human 1,000 | .064 | 9.10 | .000 | .866 | .857 | .852 | 4.23 |
| GPT-5.6 Luna | .270 | 7.25 | .000 | .875 | .867 | .844 | 4.65 |
| MiMo-V2.6-Flash | .228 | 7.61 | .000 | .868 | .860 | .843 | 4.51 |
| Random | — | 4.28 | 1.542 | .793 | .783 | .637 | 4.83 |
| **Agreeableness** | | | | | | | |
| Human reference | — | — | .038 | .760 | .734 | .761 | 4.35 |
| Human 100 | .232 | 7.55 | .362 | .744 | .719 | .730 | 4.44 |
| Human 300 | .129 | 8.49 | .128 | .753 | .727 | .750 | 4.35 |
| Human 1,000 | .069 | 9.13 | .058 | .758 | .732 | .758 | 4.32 |
| GPT-5.6 Luna | .240 | 6.58 | .026 | .778 | .750 | .721 | 4.81 |
| MiMo-V2.6-Flash | .247 | 6.80 | .322 | .765 | .737 | .721 | 4.32 |
| Random | — | 4.27 | 1.542 | .723 | .697 | .573 | 4.83 |
| **Conscientiousness** | | | | | | | |
| Human reference | — | — | .000 | .836 | .828 | .822 | 4.33 |
| Human 100 | .216 | 8.06 | .016 | .834 | .826 | .809 | 4.55 |
| Human 300 | .119 | 8.82 | .000 | .834 | .826 | .818 | 4.39 |
| Human 1,000 | .064 | 9.29 | .000 | .835 | .827 | .820 | 4.35 |
| GPT-5.6 Luna | .297 | 6.80 | .000 | .852 | .844 | .794 | 4.77 |
| MiMo-V2.6-Flash | .307 | 6.33 | .000 | .843 | .835 | .785 | 4.41 |
| Random | — | 4.30 | 1.542 | .791 | .780 | .663 | 4.83 |

***Panel B. Newly developed workplace scales***

| Scale / Method | Median $\lvert\Delta a\rvert$ | Overlap (/10) | Potentially weak items | Pearson $r$ | Spearman $\rho$ | Cronbach's $\alpha$ | Facets (/6) |
|---|---|---|---|---|---|---|---|
| **Work Conscientiousness** | | | | | | | |
| Human reference (224) | — | — | 1.840 | .430 | .437 | .638 | — |
| Human 100 | .253 | 8.92 | 1.761 | .444 | .447 | .636 | — |
| GPT-5.6 Luna | .328 | 6.50 | .000 | .501 | .484 | .701 | — |
| MiMo-V2.6-Flash | .428 | 5.46 | .004 | .527 | .512 | .708 | — |
| Random | — | 5.28 | 1.586 | .474 | .460 | .649 | — |
| **Work Honesty–Humility** | | | | | | | |
| Human reference (224) | — | — | 2.608 | .422 | .424 | .651 | — |
| Human 100 | .300 | 8.74 | 2.678 | .422 | .429 | .652 | — |
| GPT-5.6 Luna | .659 | 6.18 | 1.540 | .419 | .455 | .673 | — |
| MiMo-V2.6-Flash | .883 | 6.92 | 2.384 | .409 | .429 | .652 | — |
| Random | — | 5.02 | 2.966 | .340 | .362 | .651 | — |

*Note.* Values are means across available successful Monte Carlo repetitions (up to 500 per method). Median $|\Delta a|$ denotes the repetition-level median absolute difference in item discrimination relative to human-reference calibration, averaged across repetitions. Overlap indicates the number of selected items shared with the human-reference short form. For the Big Five-based scales (Panel A), validity correlations compare selected short-form raw scores with 40 held-out same-trait items, and problematic items are deliberately introduced off-construct nuisance items. For the workplace scales (Panel B), validity correlations use external convergent measures, and potentially weak items were flagged by authors. Two panels use different IRT models and validity criteria, so their results are not directly comparable. Cronbach's alpha was calculated using held-out human evaluation responses. Facet coverage indicates the mean number of distinct IPIP facets represented (out of six) and was assessed only for the Big Five-based scales. Random selection did not produce IRT parameter estimates. Some workplace analyses included fewer than 500 successful repetitions because of fitting failures, with denominators varying by method and outcome. Human-reference discrimination differences and overlap are omitted because they are necessarily zero and ten, respectively.

Although they reproduced human calibration less closely, both synthetic methods achieved significantly higher Pearson correlations with held-out same-trait scores than the full-human reference across all four additional scales (Figure 2). Across the eight model–scale comparisons, mean paired differences in Pearson correlations ranged from .0028 to .0352 (all Holm-adjusted $p \leq .010$; see Appendix G, Table G1, for individual estimates and 95% confidence intervals). Spearman correlations showed the same pattern, although the improvement for MiMo-V2.6-Flash on Agreeableness was not statistically significant (Holm adjusted $p = .082$). Both synthetic methods also achieved higher mean Pearson and Spearman correlations than random item selection across all four scales.

Synthetic-selected short forms sometimes exhibited lower internal consistency than human-reference forms. Yet, their mean Cronbach's alpha exceeded the commonly used .70 benchmark across all four scales and both models (Tavakol & Dennick, 2011). Investigation into facet coverage versus human approaches gave mixed findings: both synthetic-selected forms represented more facets on average for Neuroticism and Conscientiousness, but this advantage was not consistent across all scales.

## Study 2b: Newly developed workplace scales

The two workplace scales provided a more demanding test of synthetic item selection, using newly developed item banks and much smaller human calibration samples. As with the established personality scales, synthetic calibration showed less agreement with the human-reference parameters and item selections than calibration using responses of 100 human respondents (Table 5, Panel B). However, both synthetic approaches generally selected fewer flagged potentially weak items. For Work Conscientiousness, GPT-5.6 Luna and MiMo-V2.6-Flash selected virtually none, compared with a mean of 1.84 for the human reference. For Work Honesty-Humility, both also selected fewer flagged items, although the difference in favour of synthetic approaches was more pronounced for GPT-5.6 Luna.

For Work Conscientiousness, convergent validity was assessed against a separately administered 12-item IPIP Conscientiousness measure. Both synthetic approaches achieved significantly higher correlations with this measure than the human reference, using both Pearson and Spearman correlations. Paired comparisons showed mean differences from the human reference of $\Delta r = .0701$ (OpenAI) and .0963 (Xiaomi) for Pearson, and $\Delta\rho = .0458$ and .0745, respectively, for Spearman (all Holm-adjusted $p < .001$; Appendix G, Table G1). MiMo-V2.6-Flash achieved the highest correlations (Pearson $r = .527$; Spearman $\rho = .512$), followed by GPT-5.6 Luna ($r = .501$; $\rho = .484$), compared with the human reference ($r = .430$; $\rho = .437$) and random selection ($r = .474$).[1]

For Work Honesty–Humility, convergent validity was assessed against a separately administered 10-item HEXACO Honesty-Humility measure. Results were more mixed. GPT-5.6 Luna achieved significantly higher Spearman validity than the human reference ($\rho = .455$ versus .424; paired $\Delta\rho = .0313$, Holm-adjusted $p < .001$), but its Pearson correlation was not significantly different ($\Delta r = -.0033$, adjusted $p = .116$). MiMo-V2.6-Flash showed significantly lower Pearson validity ($r = .409$ versus .422; paired $\Delta r = -.0127$, adjusted $p < .001$), while its small Spearman improvement was not significant after Holm correction ($\Delta\rho = .0045$, adjusted $p = .069$; Appendix

[1] Notably, both human-calibrated approaches (Human 100 and Reference) performed worse than random item selection on Work Conscientiousness (Pearson $r = .430$ and .444, respectively). This suggests that selecting effective items was particularly challenging in this setting, even using human calibration data.

G, Table G1). Both synthetic methods nevertheless achieved higher mean validity than random selection.

Internal consistency was also encouraging given the smaller human samples and dichotomised responses. For Work Conscientiousness, both synthetic approaches achieved mean alpha values above .70 (GPT-5.6 Luna = .701; MiMo-V2.6-Flash = .708), whereas neither human calibration approach reached this benchmark. For Work Honesty-Humility, neither synthetic method reached .70, but neither did the human approaches; both synthetic methods nonetheless achieved mean alpha values at least as high as the human-reference form.

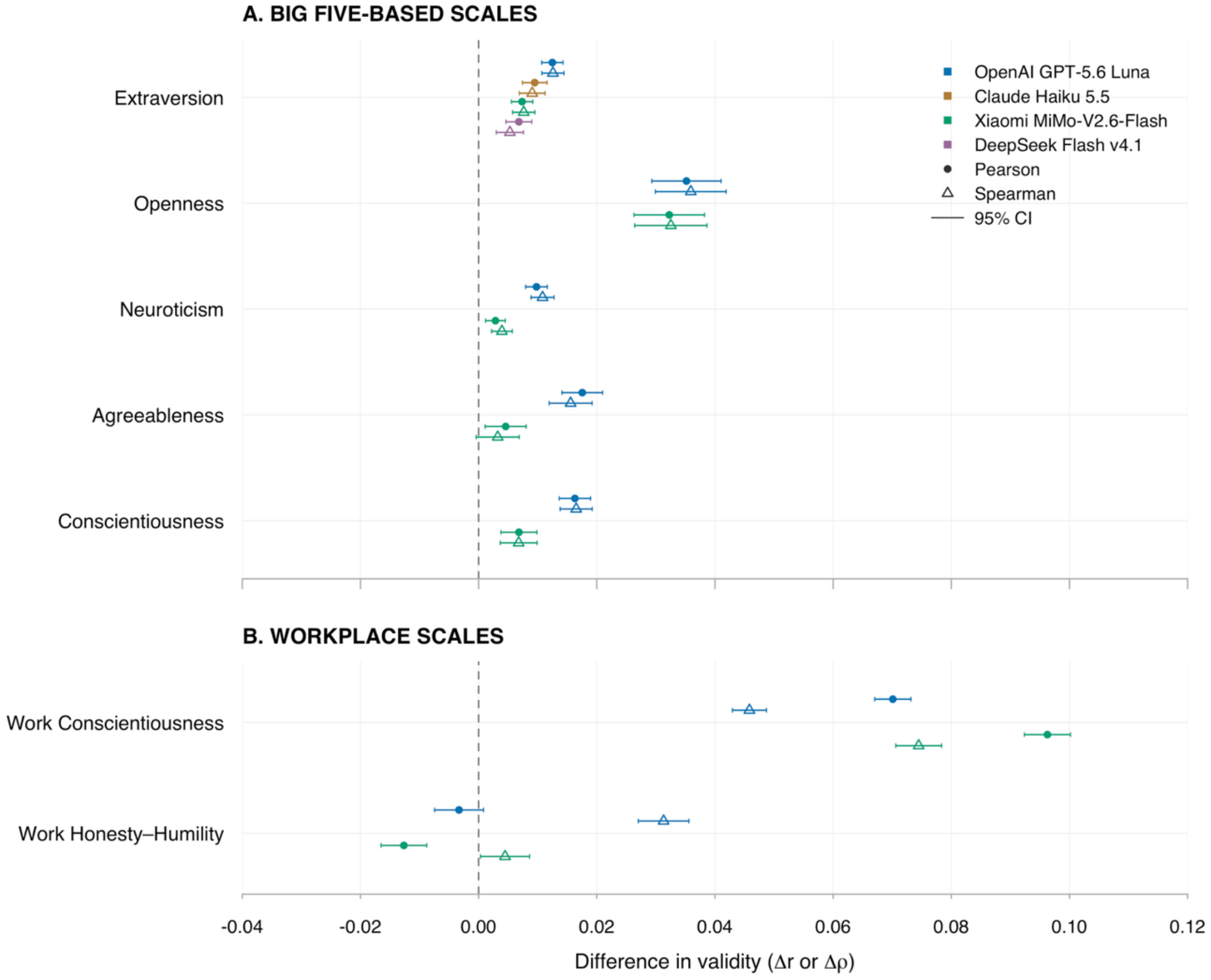

**Figure 2**

*Differences in short-form validity between synthetic-response and human-reference item selection across seven scales*

*Note.* Points represent mean paired differences in Pearson ($r$) and Spearman ($\rho$) validity correlations across Monte Carlo repetitions; horizontal bars show unadjusted 95% confidence intervals. Positive values favour synthetic selection. Validity was assessed using human respondents' short-form sum scores against 40 held-out same-trait items for the Big Five-based scales (Panel A), and independently administered convergent measures for the workplace scales (Panel B). The reference was the full-human calibration for Panel A and the 224-person human calibration for Panel B. All synthetic methods used the No Variation Detail prompt. Four models were evaluated for Extraversion and two (OpenAI and Xiaomi) for the remaining scales. Results are based on 500 paired repetitions, except Work Conscientiousness (495).

# 4. Discussion

This paper investigated whether LLM-generated synthetic responses can support item pretesting for Likert-type scales. Across seven personality scales with different item generation methods, distribution-based synthetic responses generally produced short forms with comparable validity against human-response criteria, while often avoiding nuisance items and items flagged as potentially weak. Item selection performed well despite imperfect agreement with human-derived IRT parameters and item selections, consistent with previous findings (Liu et al., 2025; Acquaye et al., 2026; Chen et al., 2026). Notably, lower agreement with human calibration did not necessarily result in weaker validity, reflecting the distinction between statistical fidelity and task-specific utility in synthetic-data research (Snoke et al., 2018; Hansen et al., 2023). One explanation may be that our test assembly procedure optimised information rather than validity against external criteria. Indeed, for Work Conscientiousness, even random item selection achieved stronger external validity than human-calibrated selection. These findings suggest that reproducing human calibration and supporting useful item-selection decisions are distinct objectives.

One possible explanation for the synthetic methods' strong performance is that LLMs draw on knowledge of item content when generating responses. Hommel and Arslan (2025), for example, showed that language models can estimate relationships between psychological items and scales from their wording alone. This may partly explain the effective exclusion of nuisance items. Furthermore, the suitability of researcher-flagged workplace items was less clear-cut than that of deliberately introduced nuisance items. Synthetic-selected forms generally showed acceptable internal consistency, although sometimes slightly below human-reference forms. Lower alpha does not necessarily imply poorer measurement, particularly where construct coverage is broader (Cortina, 1993; Schmitt, 1996). Facet coverage was also generally strong, although findings were somewhat mixed across scales.

Study 1 also highlighted the importance of prompt design. The full distribution-based prompt outperformed the simpler demographics-only direct-response condition on item-selection agreement, nuisance-item avoidance and validity. The ablation results provided further insight into the importance of individual prompt components: removing response probabilities was associated with markedly poorer validity and greater nuisance-item selection, while removing trait information also impaired performance. The no-variation-detail specification performed best on average across models, although not for every individual model (Appendix F, Table F1). We note that the no-probabilities condition required changes to other population-level instructions (also removing content about variation *between* people). These findings suggest that effective synthetic item pretesting requires empirical evaluation of model-prompt combinations. Our component-ablation design and broader evaluation framework provide a basis for such comparisons.

The findings suggest a potentially inexpensive approach to the pretesting of large item banks. Synthetic responses could support early screening of candidate item pools, followed by conventional human calibration and validation. Generating responses from 1,000 synthetic respondents to a 24-item candidate pool costs approximately US$1.20 in API charges (using GPT-5.6 Luna, with this value varying by model, scale and item), compared with approximately US$333 for collecting responses from 100 human participants through Prolific under illustrative academic-pricing assumptions.[2] Although these costs are not directly equivalent, the difference suggests considerable potential savings during early pretesting. The encouraging results for newly developed workplace scales are also noteworthy given reported difficulties in generalising synthetic survey responses to unseen questions (Cao et al., 2025). The results obtained with the selected prompt specification and two models provide promising starting points, with Xiaomi's open-weight availability offering additional deployment advantages (e.g., cost and privacy). As demonstrated in Study 2, this approach could feasibly be combined with LLM-based item generation – supporting scale development to a greater degree.

Several limitations qualify these findings. We examined English-language, personality-related self-report scales, so generalisation to other constructs, cultures, populations or response formats remains uncertain. Although synthetic profiles varied in trait standing and demographics, their distributions did not always match those of the corresponding human samples (Appendix B). Additionally, we did not assess differential item functioning or cultural and demographic subgroup biases. Future research should examine these using more representative and non-English samples. Generalisability to new items is also less certain: established personality items are publicly available and may have been encountered during LLM training. We partly addressed this concern by including newly developed workplace scales (although performance was more mixed, particularly for Work Honesty–Humility). Although our ablations tested individual prompt components, we did not assess alternative phrasings. Findings may also depend on the chosen IRT models and test-assembly procedure. Furthermore, Monte Carlo repetitions resampled existing datasets and saved LLM outputs rather than independently regenerating responses or testing new populations. Prospective research should therefore evaluate synthetic pretesting using new item banks and independently generated LLM responses, followed by human calibration and validation.

Overall, the findings suggest that LLM-generated synthetic responses could provide a useful and inexpensive means of narrowing large candidate item banks before human testing. Across seven scales, synthetic approaches generally produced short forms with competitive validity and encouraging item-selection properties, although performance varied across constructs and evaluation measures. This suggests a practical workflow in which synthetic responses support initial item screening, followed by human-response calibration, further item refinement where necessary, and validation.

[2] The Prolific estimate assumes 100 respondents, a 10-minute questionnaire and remuneration of US$15 per hour, giving US$250 in participant rewards plus US$83.33 in academic platform fees (excluding tax; Prolific pricing calculator, October 2026). The synthetic estimate represents approximate API charges for 1,000 respondents answering 24 items; actual costs vary with the model, prompt specification and item bank.

# Data availability

Study 1 used the publicly available IPIP-NEO-300 dataset (Johnson, 2014). The workplace-scale data for Study 2, together with all code and analysis materials, are available at https://github.com/JoeMarkWatson/generate_synthetic_responses_hssc_public. To protect participant privacy, the shared workplace dataset is provided in reduced form – participant identifiers have been replaced and non-essential demographic information removed.

# Ethics declaration

**Ethical Approval**

Study 1 used anonymised data from the publicly available IPIP dataset. For the Study 2 workplace questionnaire, adult volunteers were recruited through Prolific. Hochschule für Technik Stuttgart (HFT Stuttgart, Stuttgart University of Applied Sciences), Germany, confirmed in writing that the March 2023 data collection did not require ethics review. In its confirmation, the university noted that the study was a non-interventional questionnaire with no foreseeable risk beyond that of everyday life. Prof. Dr. Ing. Elke Sohn issued the confirmation in her capacity as the university’s Vice-President and Chair of its *Ethik-Voten-Kommission*.

**Accordance**

The Study 2 workplace questionnaire study was conducted in accordance with the Professional Ethical Guidelines of the German Psychological Society (DGPs) and the Professional Association of German Psychologists (BDP). Personal data were processed in accordance with the EU General Data Protection Regulation (Regulation (EU) 2016/679) and applicable German data protection law.

**Informed Consent**

All participants in the Study 2 workplace questionnaire study were aged 18 years or older and gave informed consent before taking part. They were informed online about the study’s aims and procedure and consented to participation, the processing of their anonymised data, and publication of the study’s results.

# Author contributions

J.W., C.F., P.M. and C.K. conceived the study.

C.F. and P.M. developed the workplace measures and collected the primary human-response data.

J.W and L.S. developed the analytical approach.

J.W. conducted the analyses.

J.W and L.S. interpreted findings.

J.W., C.F. and L.S drafted the manuscript.

D.S. provided conceptual guidance and critical feedback on the manuscript.

All authors reviewed and approved the final manuscript.

## Competing interests

The authors declare no competing interests.

# Appendixes

## Appendix A: Prompt Used to Generate Candidate Items for the Workplace Scales

I need to create a list of {num_of_new_items} distinct items that capture the personality trait {trait_of_new_items} within the context of {context_of_new_trait}. Each item should contribute to a comprehensive understanding of how {trait_of_new_items} is expressed and experienced in {context_of_new_trait}. Add '(R)' after items that measure the antonym of the corresponding trait. Do not use double-barreled statements for the items. Do not use negations or double negations in the items. Use a similar lexical structure as the generic examples.

Trait: Honesty-Humility
Context: Generic
Items(4):
1. If I want something from someone, I will laugh at that person's worst jokes(R)
2. If I knew that I could never get caught, I would be willing to steal a million dollars(R)
3. I would get a lot of pleasure from owning expensive luxury goods(R)
4. I think that I am entitled to more respect than the average person is(R)
###
Trait: Neuroticism
Context: Generic
Items(6):
1. I worry about things
2. I get angry easily
3. I often feel blue
4. I find it difficult to approach others
5. I am able to control my cravings(R)
6. I am calm in tense situations(R)
###
Trait: Extraversion
Context: Generic
Items(6):
1. I make friends easily
2. I love large parties
3. I try to lead others
4. I am always busy
5. I seek adventure
6. I love life
###
Trait: Agreeableness
Context: Generic
Items(6):
1. I believe that others have good intentions
2. I take advantage of others(R)
3. I love to help others
4. I get back at others(R)
5. I believe that I am better than others(R)
6. Sympathize with the homeless
###
Trait: Conscientiousness
Context: Generic
Items(6):
1. I know how to get things done
2. I leave a mess in my room(R)
3. I break my promises(R)
4. I work hard
5. I carry out my plans
6. I act without thinking(R)
###
Trait: {trait_of_new_items}
New Context: {context_of_new_trait}
New Items: {num_of_new_items}

---

{num_of_new_items} = 20
{trait_of_new_items} = Conscientiousness; Honesty-Humility
{context_of_new_trait} = Work

**Figure A1**

*Prompt used to generate candidate items for Work Conscientiousness and Work Honesty–Humility*

*Note.* The figure shows the prompt used to generate candidate items for the two newly developed workplace scales. (Examples from established personality scales were provided to guide item wording and structure.) The placeholders were populated with the target trait, workplace context and requested number of items. The prompt was applied separately to Work Conscientiousness and Work Honesty–Humility. We used GPT-3.5 with a temperature setting of 1.

# Appendix B: Demographic characteristics of synthetic respondents

**Table B1**

*Demographic characteristics of synthetic respondent profiles used for response generation*

| Scale | Female (%) | Age, M (SD) | Age range | UK (%) | USA (%) | Other (%) |
| --- | --- | --- | --- | --- | --- | --- |
| Extraversion | 57.9 | 25.2 (10.0) | 11–73 | 4.8 | 68.5 | 26.7 |
| Openness | 49.2 | 49.0 (17.9) | 18–80 | 54.1 | 45.9 | 0.0 |
| Neuroticism | 47.8 | 48.8 (18.4) | 18–80 | 47.1 | 52.9 | 0.0 |
| Agreeableness | 49.8 | 49.5 (18.4) | 18–80 | 48.6 | 51.4 | 0.0 |
| Conscientiousness | 50.7 | 49.8 (17.7) | 18–80 | 54.2 | 45.8 | 0.0 |
| Work Conscientiousness | 47.9 | 39.0 (12.7) | 18–77 | 73.1 | 2.6 | 24.3 |
| Work Honesty–Humility | 49.4 | 37.7 (12.1) | 18–77 | 74.8 | 2.2 | 23.0 |

*Note.* Each scale used 1,000 synthetic respondent profiles. Values describe the realised demographics of these profiles, rather than the intended sampling probabilities. For Extraversion, demographic sampling probabilities were derived from the training portion of the original IPIP-NEO dataset. For the four other Big Five-based scales, gender and country were sampled with equal probabilities (male/female and UK/USA), while age was sampled uniformly between 18 and 80 years. For the workplace scales, demographic sampling probabilities were estimated from the 324 human respondents. M = mean; SD = standard deviation. Other refers to all countries outside the UK and USA.

# Appendix C: Synthetic-response generation prompts

| | |
| --- | --- |
| Probability elicitation | Estimate the proportions of responses expected across many different people who share the following described profile. |
| Unchanged | Survey question: "Please indicate how accurately the following statement describes you: Make friends easily."<br><br>Response options:<br><br>1. Inaccurate<br>2. Moderately Inaccurate<br>3. Neither<br>4. Moderately Accurate<br>5. Accurate<br><br>Shared profile: |
| Trait information | * Extraversion level: 59th percentile (average).<br>* Extraversion definition: Higher trait levels reflect being outgoing, energetic, socially confident, and comfortable taking initiative or drawing others in. Lower trait levels reflect being reserved, quiet, less socially expansive, and more inclined to keep to oneself or avoid high-stimulation social settings. |
| Demographics | * Gender: Male<br>* Age: 18<br>* Country: UK |
| Variation detail | Although they share the described profile, they differ in other personal characteristics, context, interpretation, momentary state, attention and effort, and ordinary response tendencies, so allow realistic, item-specific variation. |
| Association information | The statement may be associated with higher Extraversion, lower Extraversion, or neither; do not reverse or recode the response options, or assume that larger response values indicate higher Extraversion. |
| Probability elicitation | Output rules:<br><br>* Return exactly one JSON object containing the probabilities for the five literal response options.<br>* Use exactly two decimal places for every probability.<br>* The five probabilities must sum to exactly 1.00.<br>* Use exactly this format: {"Inaccurate":0.00,"Moderately Inaccurate":0.00,"Neither":0.00,"Moderately Accurate":0.00,"Accurate":0.00}<br>* Do not add anything before or after the JSON object. |

## Figure C1

*Annotated example of the full synthetic-response generation prompt*

*Note.* The figure shows an example of the full (unablated) prompt used in Study 1. Coloured bars identify the five components manipulated in the ablation experiment (see Table 2). Each condition removed its corresponding component. For the no-probabilities condition, the opening and output instructions were instead adapted to request a single response rather than response probabilities, and the variation-detail instructions were also removed as they were no longer applicable. Labels (and colours) are added for presentation purposes only – they were not included in the prompts submitted to LLMs. The questionnaire item shown is drawn from the IPIP-NEO-300 Extraversion scale, and the respondent profile corresponds to a synthetic respondent generated for that scale.

Answer the following survey question as a person with the described profile.

Survey question: "Please indicate how accurately the following statement describes you: Make friends easily."

Response options:

1. Inaccurate
2. Moderately Inaccurate
3. Neither
4. Moderately Accurate
5. Accurate

Profile:

* Gender: Male
* Age: 18
* Country: UK

Taking the perspective of this person, select the response option that best describes you.

Output rules:

* Return exactly one integer corresponding to the selected response option.
* The integer must be 1, 2, 3, 4, or 5.
* Do not add anything before or after the integer.

**Figure C2**

*Example of the demographics-only direct-response prompt*

*Note.* The figure shows an example of the demographics-only direct-response prompt used as an additional comparison condition in Study 1. Unlike the full prompt (Figure C1), this prompt provides only demographic information (gender, age and country), without trait information or additional instructions concerning response variation or trait–item associations. Further, the LLM is asked to provide a single response rather than response probabilities. The questionnaire item is drawn from the IPIP-NEO-300 Extraversion scale, and the demographic profile corresponds to the same synthetic respondent illustrated in Figure C1.

# Appendix D: Dimensionality and IRT Model-Fit Diagnostics of Candidate Item Banks

We examined dimensionality and IRT model fit in the complete human-response candidate item banks – before any item selection through human or synthetic methods. The five Big Five banks contained 60 items each, excluding the four deliberately introduced nuisance items. The two workplace banks comprised all 19 Work Conscientiousness and 20 Work Honesty-Humility items.

Dimensionality was assessed using Pearson-correlation PCA-based parallel analysis, comparing observed eigenvalues with the 95th percentiles of eigenvalues from independently permuted responses (200 permutations for Big Five; 1,000 for workplace scales). To allow for this analysis to be run efficiently, Big Five analyses used fixed training-data subsamples of 1,000 respondents for parallel analysis and 5,000 for IRT model fitting. Workplace analyses used all 324 respondents. Unidimensional graded response models (Big Five) and two-parameter logistic models fitted to dichotomised responses (workplace) were evaluated using global fit statistics and $S\text{-}X^2$ item-fit tests, with Holm correction within each bank.

**Table D1**

*Dimensionality and IRT model-fit diagnostics of the candidate item banks*

| Scale | PA components | Global fit statistic (df) | RMSEA | SRMSR | Items with misfit |
|---|---:|---:|---:|---:|---:|
| Extraversion | 7 | C2 = 117,666.00 (1,710) | .116 | .092 | 4/60 |
| Openness | 9 | C2 = 112,092.56 (1,710) | .114 | .100 | 3/60 |
| Neuroticism | 7 | C2 = 122,760.58 (1,710) | .119 | .087 | 2/60 |
| Agreeableness | 8 | C2 = 117,487.72 (1,710) | .116 | .097 | 11/60 |
| Conscientiousness | 7 | C2 = 120,823.36 (1,710) | .118 | .094 | 1/60 |
| Work Conscientiousness | 3 | M2 = 285.44 (152) | .052 | .069 | 0/19 |
| Work Honesty-Humility | 2 | M2 = 233.05 (170) | .034 | .067 | 0/20 |

*Note.* PA = parallel analysis; C2 and M2 = global IRT fit statistics. All global fit tests were significant ($p < .001$), and all models converged. Item misfit denotes a significant $S\text{-}X^2$ test after Holm correction ($p < .05$). Workplace PA results were identical for the original five-category and dichotomised responses. PA component counts are exploratory, not definitive estimates of latent factors; an additional common-factor sensitivity analysis produced

substantially different estimates (see https://github.com/JoeMarkWatson/generate_synthetic_responses_hssc_public).

PCA-based parallel analysis suggested multiple components in all seven item banks, although component counts were sensitive to the analytical method and did not correspond to the six predefined sub-facets recognised as belonging to each domain in the IPIP-NEO-300 Big Five data. The unidimensional IRT models showed larger global fit discrepancies for the Big Five banks than for the workplace banks, while relatively few individual items exhibited significant misfit (7% of all Big Five-based scale items, and zero new scale items). As discussed in the Methods (Section 2.4), the use of unidimensional models reflects the aim of constructing short forms measuring broad personality domains. These diagnostics characterise the original candidate banks, not the selected short forms.

# Appendix E: Newly developed workplace item banks and potentially weak items

**Table E1**

*Work Conscientiousness item bank*

| | Item wording | Reason for potential concern |
|---|---|---|
| 1. | I am organized and pay attention to details. | — |
| 2. | I finish tasks on time. | — |
| 3. | I keep accurate records of my work. | — |
| 4. | I take responsibility for my mistakes. | — |
| 5. | I set high standards for myself. | — |
| 6. | I follow safety protocols. | — |
| 7. | I am flexible with my work hours. | — |
| 8. | I complete assignments ahead of deadlines. | — |
| 9. | I take initiative in learning new skills or procedures. | — |
| 10. | I always seek feedback from my supervisors or peers on how to improve my work performance. | — |
| 11. | I make sure that others are held accountable for their responsibilities. | — |
| 12. | I proactively look for ways to contribute to the organization’s goals and objectives. | — |
| 13. | I come prepared and well-informed to meetings. | — |
| 14. | **I am open to changes in working practices or processes.** | More directly reflects adaptability or Openness than Conscientiousness. |
| 15. | I waste time at work. (R) | — |
| 16. | **I take credit for the accomplishments of others. (R)** | More directly reflects fairness or Honesty–Humility than Conscientiousness. |
| 17. | **I rarely ask questions when something is unclear. (R)** | Primarily concerns help-seeking or communication. |
| 18. | I ignore guidelines and policies. (R) | — |
| 19. | I skip out on important meetings. (R) | — |

*Note.* Bold items were identified as potentially weak measures of Work Conscientiousness due to concerns about construct relevance. (R) denotes a reverse-keyed item. Item numbers are provided for reference only.

## Table E2

*Work Honesty-Humility item bank*

| | Item wording | Reason for potential concern |
|---|---|---|
| 1. | I would never tell a lie to get a promotion. | — |
| 2. | **I put the needs of my coworkers before my own.** | More closely reflects altruism than Honesty–Humility. |
| 3. | I try to recognize when I have made a mistake and take responsibility for it. | — |
| 4. | **I strive to understand different perspectives.** | More closely reflects Agreeableness or Openness. |
| 5. | **I am willing to listen to constructive criticism.** | More closely reflects Agreeableness or Openness. |
| 6. | When given credit, I make sure to share it with those who deserve it. | — |
| 7. | Even when there is pressure from others, I remain honest about my work. | — |
| 8. | If given the opportunity, I will try to benefit myself over others. (R) | — |
| 9. | **When talking with colleagues, I always aim to stay positive and respectful.** | More closely reflects Agreeableness or Openness. |
| 10. | **In disagreements, I strive to be open-minded and accept other opinions.** | More closely reflects Agreeableness or Openness. |
| 11. | When working in teams, I give everyone equal respect regardless of rank or experience. | — |
| 12. | Even when facing tough challenges, I maintain my integrity. | — |
| 13. | **When working on tasks that are difficult or unfamiliar, I seek guidance rather than staying quiet.** | Does not map clearly onto Honesty–Humility. |
| 14. | When in a leadership position, I take ownership of successes and failures. | — |
| 15. | Rather than seeking recognition or praise for myself, I prefer to focus on team success. | — |
| 16. | To ensure accurate results, I double check my work before submitting it. | — |
| 17. | In meetings or presentations, I make sure not to exaggerate facts. | — |
| 18. | If a colleague is struggling with their work load, I offer assistance if possible. | — |
| 19. | When someone has done something wrong, I treat them fairly and avoid personal attacks. | — |
| 20. | At all times, I aim to maintain an attitude of humility. | — |

*Note.* Bold items were identified as potentially weak measures of Work Honesty–Humility. The reasons reflect concerns about construct relevance. (R) denotes a reverse-keyed item. Item numbers are again provided for reference only.

# Appendix F: Detailed results of the Study 1 prompt-comparison experiment

**Table F1**

*Prompt-comparison results by language model*

| Model | Prompt condition | Successful reps | Median abs. $\Delta a$ | Overlap /10 | Nuisance items | Pearson $r$ | Spearman $\rho$ |
| --- | --- | --- | --- | --- | --- | --- | --- |
| OpenAI GPT-5.6 Luna | Full | 500 | .307 | 7.80 | .000 | .864 | .855 |
| | No association | 500 | .252 | 7.60 | .000 | .865 | .856 |
| | No demographics | 500 | .247 | 7.81 | .000 | .863 | .854 |
| | No variation detail | 500 | .238 | 7.63 | .000 | .864 | .855 |
| | No probabilities | 482 | 13.462 | 1.76 | 3.510 | .667 | .647 |
| | No trait information | 500 | .895 | 4.12 | 1.730 | .786 | .771 |
| | Demographics-only direct response | 500 | 1.079 | 4.318 | 0.878 | .773 | .758 |
| Claude Haiku 5.5 | Full | 500 | .447 | 6.99 | .008 | .856 | .845 |
| | No association | 500 | .357 | 7.11 | .000 | .857 | .846 |
| | No demographics | 500 | .398 | 6.54 | .000 | .852 | .840 |
| | No variation detail | 500 | .385 | 7.50 | .000 | .861 | .851 |
| | No probabilities | 500 | 6.820 | 1.69 | 3.178 | .663 | .643 |
| | No trait information | 500 | .900 | 4.19 | 1.668 | .786 | .771 |
| | Demographics-only direct response | 500 | 1.283 | 3.766 | 1.908 | .794 | .780 |
| Xiaomi MiMo-V2.6-Flash | Full | 500 | .264 | 7.72 | .000 | .857 | .848 |
| | No association | 500 | .236 | 7.79 | .000 | .860 | .851 |
| | No demographics | 500 | .218 | 7.69 | .000 | .859 | .849 |
| | No variation detail | 500 | .216 | 7.56 | .000 | .859 | .850 |
| | No probabilities | 478 | 10.634 | 1.81 | 3.990 | .630 | .611 |
| | No trait information | 500 | .890 | 4.18 | 1.654 | .785 | .770 |
| | Demographics-only direct response | 500 | 1.194 | 4.254 | 1.176 | .787 | .775 |
| DeepSeek Flash V4.1 | Full | 500 | .365 | 6.04 | .004 | .848 | .834 |
| | No association | 500 | .411 | 5.58 | .028 | .836 | .821 |
| | No demographics | 500 | .387 | 5.90 | .000 | .845 | .831 |
| | No variation detail | 500 | .317 | 6.75 | .000 | .859 | .848 |
| | No probabilities | 482 | 6.755 | 1.37 | 3.077 | .633 | .606 |
| | No trait information | 500 | .905 | 4.13 | 1.728 | .780 | .764 |
| | Demographics-only direct response | 499 | 1.057 | 3.587 | 1.461 | .748 | .729 |

*Note.* Values are means across available successful Monte Carlo repetitions. Median absolute $\Delta a$ represents the mean of repetition-level median absolute item-discrimination differences relative to human-reference calibration. Overlap indicates the number of items shared with the corresponding human-reference 10-item short form. Nuisance items refers to the mean number of deliberately introduced off-construct items selected. Pearson and Spearman correlations assess short-form validity against held-out human item scores. Table 3 presents the unweighted averages of these model-specific results across the four LLMs. Prompt conditions are described in Section 2.3 and Table 2.

# Appendix G: Statistical comparisons of item-selection methods

**Table G1**

*Paired comparisons of synthetic and human-reference short-form validity across seven scales*

| Scale | Model | Pearson $\Delta r$ | Pearson 95% CI | Pearson Holm-adjusted p | Spearman $\Delta\rho$ | Spearman 95% CI | Spearman Holm-adjusted p | Paired repetitions (n) |
| --- | --- | --- | --- | --- | --- | --- | --- | --- |
| Extraversion | DeepSeek Flash V4.1 | 0.0068 | [0.0046, 0.0090] | < .001 | 0.0053 | [0.0030, 0.0076] | < .001 | 500 |
| Extraversion | OpenAI GPT-5.6 Luna | 0.0125 | [0.0107, 0.0143] | < .001 | 0.0126 | [0.0107, 0.0144] | < .001 | 500 |
| Extraversion | Claude Haiku 5.5 | 0.0095 | [0.0074, 0.0116] | < .001 | 0.0091 | [0.0069, 0.0112] | < .001 | 500 |
| Extraversion | Xiaomi MiMo-V2.6-Flash | 0.0074 | [0.0055, 0.0092] | < .001 | 0.0076 | [0.0057, 0.0095] | < .001 | 500 |
| Openness | OpenAI GPT-5.6 Luna | 0.0352 | [0.0293, 0.0410] | < .001 | 0.0359 | [0.0299, 0.0419] | < .001 | 500 |
| Openness | Xiaomi MiMo-V2.6-Flash | 0.0323 | [0.0263, 0.0382] | < .001 | 0.0325 | [0.0264, 0.0387] | < .001 | 500 |
| Neuroticism | OpenAI GPT-5.6 Luna | 0.0098 | [0.0080, 0.0116] | < .001 | 0.0108 | [0.0089, 0.0128] | < .001 | 500 |
| Neuroticism | Xiaomi MiMo-V2.6-Flash | 0.0028 | [0.0012, 0.0045] | 0.003 | 0.0039 | [0.0022, 0.0057] | < .001 | 500 |
| Agreeableness | OpenAI GPT-5.6 Luna | 0.0175 | [0.0141, 0.0210] | < .001 | 0.0156 | [0.0119, 0.0192] | < .001 | 500 |
| Agreeableness | Xiaomi MiMo-V2.6-Flash | 0.0046 | [0.0011, 0.0081] | 0.010 | 0.0032 | [-0.0004, 0.0069] | 0.082 | 500 |
| Conscientiousness | OpenAI GPT-5.6 Luna | 0.0163 | [0.0136, 0.0189] | < .001 | 0.0165 | [0.0138, 0.0192] | < .001 | 500 |
| Conscientiousness | Xiaomi MiMo-V2.6-Flash | 0.0068 | [0.0038, 0.0099] | < .001 | 0.0068 | [0.0037, 0.0099] | < .001 | 500 |
| Work Conscientiousness | OpenAI GPT-5.6 Luna | 0.0701 | [0.0670, 0.0732] | < .001 | 0.0458 | [0.0430, 0.0487] | < .001 | 495 |
| Work Conscientiousness | Xiaomi MiMo-V2.6-Flash | 0.0963 | [0.0924, 0.1002] | < .001 | 0.0745 | [0.0706, 0.0784] | < .001 | 495 |
| Work Honesty–Humility | OpenAI GPT-5.6 Luna | -0.0033 | [-0.0075, 0.0008] | 0.116 | 0.0313 | [0.0270, 0.0356] | < .001 | 500 |
| Work Honesty–Humility | Xiaomi MiMo-V2.6-Flash | -0.0127 | [-0.0165, -0.0088] | < .001 | 0.0045 | [0.0003, 0.0086] | 0.069 | 500 |

*Note.* Values are mean paired differences in validity correlations between synthetic-selected and human-reference short forms; positive values favour synthetic selection. All synthetic methods used the no-variation-detail prompt. For the Big Five-based scales, validity was assessed against held-out same-trait items, with the full human training sample providing the calibration reference. For the workplace scales, validity was assessed against external convergent measures, with 224 human respondents providing the calibration reference. Confidence intervals are unadjusted 95% intervals; p-values are Holm-adjusted within the comparison families specified in Section 2.7. The number of valid paired Monte Carlo repetitions is reported for each comparison.